\documentclass[10pt,twocolumn,letterpaper]{article}

\usepackage{iftex}
\ifpdf
\usepackage[pagenumbers]{cvpr}

\usepackage[T1]{fontenc}
\usepackage{multirow}

\AtEndPreamble{%
    \crefname{figure}{Fig.}{Figs.}%
    \Crefname{figure}{Fig.}{Figs.}%
    \crefname{table}{Tab.}{Tabs.}%
    \Crefname{table}{Tab.}{Tabs.}%
}

\definecolor{rwrevision}{rgb}{0,0,0}
\newcommand{\rwadd}[1]{\leavevmode{\color{rwrevision}\hypersetup{citecolor=rwrevision}#1}}

\usepackage{microtype}

\usepackage[normalem]{ulem}

\definecolor{cvprblue}{rgb}{0.21,0.49,0.74}
\usepackage[pagebackref,breaklinks,colorlinks,allcolors=cvprblue]{hyperref}

\else
    \usepackage{graphicx,amsmath,amssymb,booktabs,multirow,caption,xcolor}
    \usepackage[numbers,sort&compress]{natbib}
    \usepackage{hyperref}
    \usepackage[capitalize]{cleveref}
    \crefname{figure}{Fig.}{Figs.}
    \Crefname{figure}{Fig.}{Figs.}
    \crefname{table}{Tab.}{Tabs.}
    \Crefname{table}{Tab.}{Tabs.}
    \newcommand{\rwadd}[1]{#1}
\fi

\def\confName{CVPR}
\def\confYear{2027}
\definecolor{projectpink}{HTML}{EC008C}
\newcommand{\projectwebsite}{{\small\fontencoding{OT1}\fontfamily{cmtt}\selectfont
    \href{https://casual-exo2ego.github.io/}{\textcolor{projectpink}{https://casual-exo2ego.github.io/}}}}

\title{Casual Exo2Ego: From Third-Person Recordings to First-Person Videos}

\author{%
    Meng-Li Shih\textsuperscript{1}\quad
    Yu-Hsuan Yeh\quad
    Yu-Lun Liu\textsuperscript{2}\quad
    Brian Curless\textsuperscript{1}\\
    \textsuperscript{1}University of Washington\quad
    \textsuperscript{2}National Yang Ming Chiao Tung University%
}
\hypersetup{pdfauthor={Meng-Li Shih, Yu-Hsuan Yeh, Yu-Lun Liu, Brian Curless}}

\ifpdf
\makeatletter
\g@addto@macro\@author{\\\projectwebsite}
\patchcmd{\@maketitle}{\vskip .375in}{\vskip 0pt}{}{}
\patchcmd{\@maketitle}{\vspace*{12pt}}{\vspace*{-2pt}}{}{}
\g@addto@macro\@maketitle{\ifpdf
\par\noindent
\begin{minipage}{\textwidth}
    \def\teasercaption{\captionof{figure}}
\else
    \begin{figure}
    \let\teasercaption\caption
\fi
    \centering
    \includegraphics[width=\linewidth]{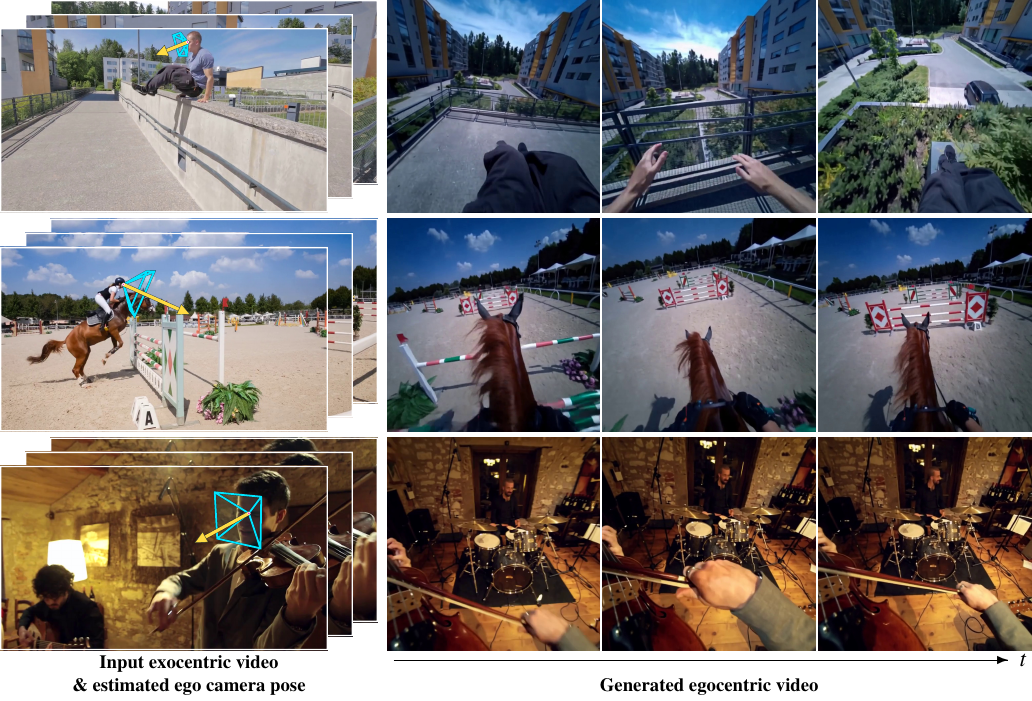}
    \captionsetup{hypcap=false,skip=2pt}
    \teasercaption{\textbf{Casual exocentric-to-egocentric video synthesis}
    (videos on the supplementary website).}
    \label{fig:teaser}
\ifpdf
\end{minipage}
\par\vspace{10pt}
\else
    \end{figure}
\fi
}
\makeatother
\else
\date{\projectwebsite}
\fi

\begin{document}
\maketitle
\begin{abstract}
Generating a first-person video from a casual third-person recording
requires showing the same activity from a very different viewpoint.
This task becomes especially challenging when the recording camera
moves. To address this challenge, we introduce Casual Exo2Ego, a
framework that generates egocentric video from a single monocular
exocentric video. Our method combines reconstructed scene geometry,
human motion, and camera cues to guide a pretrained video generator.
To support diverse activities and camera motion, we train the model
on real and synthetic data covering recordings from both static and
moving cameras. Quantitative evaluations on Ego-Exo4D and Nymeria
show that our method improves visual fidelity and video quality
over existing methods. Additionally,
qualitative results on DAVIS demonstrate the method's effectiveness
on casual, in-the-wild recordings.
\end{abstract}

\ifpdf\else
    \ifpdf
\par\noindent
\begin{minipage}{\textwidth}
    \def\teasercaption{\captionof{figure}}
\else
    \begin{figure}
    \let\teasercaption\caption
\fi
    \centering
    \includegraphics[width=\linewidth]{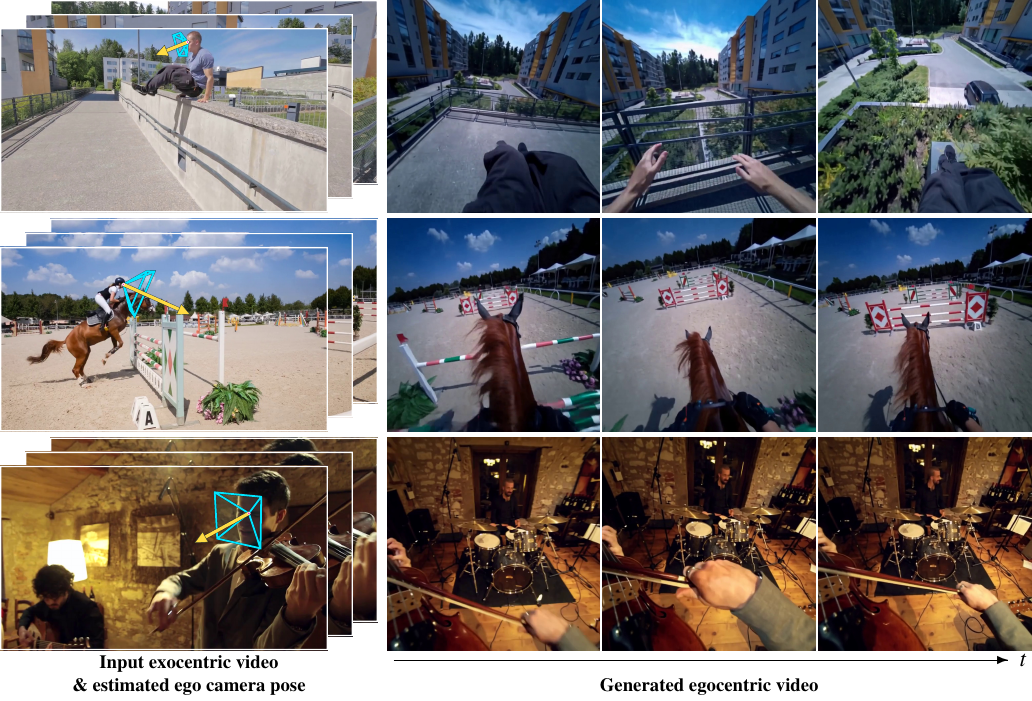}
    \captionsetup{hypcap=false,skip=2pt}
    \teasercaption{\textbf{Casual exocentric-to-egocentric video synthesis}
    (videos on the supplementary website).}
    \label{fig:teaser}
\ifpdf
\end{minipage}
\par\vspace{10pt}
\else
    \end{figure}
\fi

\fi
\section{Introduction}
\label{sec:introduction}

Everyday videos capture people cooking meals, dancing with a
partner, or hiking along a trail. These recordings show an activity
from an observer's viewpoint, leaving us to imagine how the same
moment appears through the performer's eyes. Our work aims to
synthesize this first-person (i.e., egocentric) perspective from
a single casually recorded third-person (i.e., exocentric) video,
including recordings in which the camera moves. This capability
could enable new ways to experience recorded
activities and provide additional training data for egocentric
learning without requiring a first-person camera during
capture~\cite{egoexowm}.

\begin{figure}[t]
    \centering
    \includegraphics[width=\columnwidth]{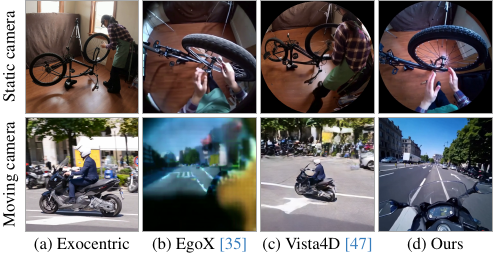}
    \caption{\textbf{Egocentric synthesis from casual recordings.}
    EgoX~\cite{egox} produces plausible results with a static exocentric camera
    (top) but severe visual artifacts with a moving one (bottom).
    Vista4D~\cite{vista4d} retains an exocentric viewpoint in both examples,
    while our method synthesizes first-person views in both settings.}
    \label{fig:motivation}
\end{figure}

Ego-view synthesis must preserve the activity and its timing while
depicting the scene from the performer's first-person perspective,
including regions not visible in the exocentric video. Several recent
exocentric-to-egocentric synthesis methods focus on settings with
static or nearly static exocentric cameras~\cite{egox,egoexowm,lego}.
In casual recordings, however, the exocentric camera may move with
or around the performer. The resulting image motion combines camera
and human motion, making it harder to reconstruct the performer's
first-person view consistently over time (\cref{fig:motivation}).

\suppressfloats[t]

To address this challenge, we propose a pipeline for synthesizing
egocentric video from a single in-the-wild exocentric video. We begin by
reconstructing scene geometry, estimating
exocentric camera motion~\cite{pi3}, and recovering the performer's
body motion~\cite{sambody4d}. We then align the body with the scene
to derive an egocentric camera trajectory from the head pose.

Along this estimated ego trajectory, we render three conditions and
combine them with the exocentric video to guide a pretrained video
generator~\cite{minimaxh3}. A projected RGB prior anchors observed
scene appearance, a body render describes the performer's motion,
and a synthetic lattice adapted from Wonder~\cite{wonder} encodes
egocentric camera motion, field of view, and lens distortion even
where the projected RGB prior is incomplete.

To support synthesis from both static and moving exocentric
cameras, we train the model on a mixture of six real and synthetic
datasets containing exocentric videos from both settings.
Quantitative results on Ego-Exo4D~\cite{egoexo4d} and
Nymeria~\cite{nymeria}, together with qualitative comparisons on
these datasets and DAVIS~\cite{davis2016,davis2017}, demonstrate
significant improvements in visual quality and fidelity over baseline
methods~\cite{egox,vista4d,crossviewwarp}.

Our contributions are threefold:
\begin{itemize}
    \item A framework for egocentric video synthesis from a single
    casual exocentric video, including moving-camera recordings.

    \item Compact body and lattice conditioning with
    spatial alignment and temporally local attention to encode
    human motion and ego camera information.

    \item A curated training mixture covering diverse
    activities, hand--object interactions, and exocentric camera motion.
\end{itemize}

\begin{figure*}[t]
    \centering
    \includegraphics[width=\textwidth]{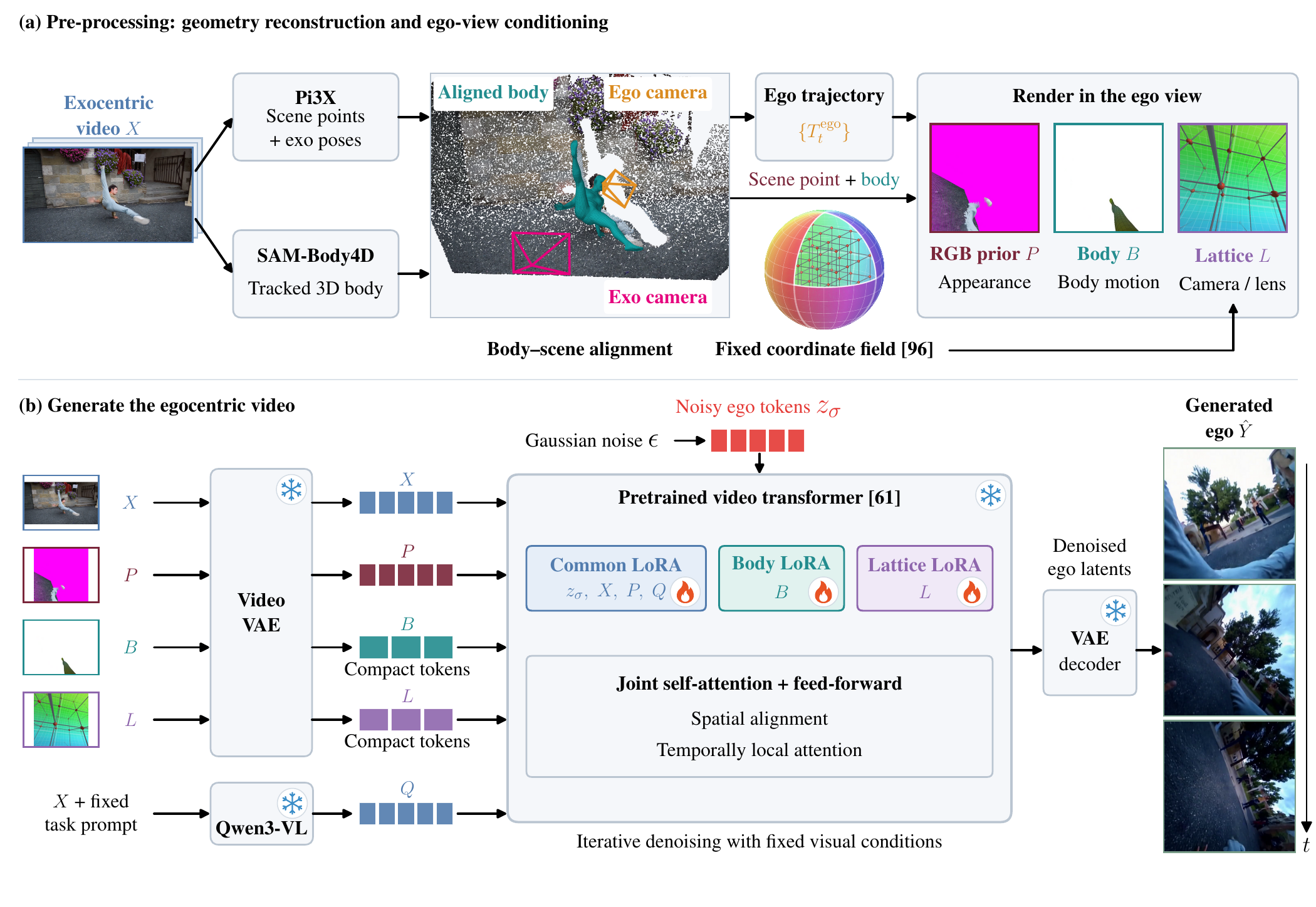}
    \caption{\textbf{Method overview.}
    (a) Pre-processing (\cref{sec:preprocessing}).
    From a monocular exocentric video and a selected person, we reconstruct
    scene geometry and body motion, align them to estimate the head-mounted
    ego-camera trajectory, and render three conditions: the projected RGB
    prior $P$, body $B$, and lattice $L$.
    The fixed synthetic coordinate field (shown schematically), adapted from
    Wonder~\cite{wonder}, is rendered along the ego trajectory to produce $L$.
    (b) Frozen encoders provide visual tokens and Qwen context $Q$.
    A frozen video transformer (i.e., the MiniMax-H3 Ref2VA model~\cite{minimaxh3})
    with trainable common, body, and lattice LoRA adapters denoises ego tokens,
    which the VAE decodes into $\hat{Y}$.
    See \cref{fig:spatiotemporal_alignment} for spatial alignment and
    local attention details.}
    \label{fig:method_overview}
\end{figure*}

\section{Related Work}
\label{sec:related_work}

\paragraph{Exocentric-to-egocentric synthesis.}
Exocentric-to-egocentric synthesis generates a performer's
first-person view from external observations of the same activity~\rwadd{\cite{third2first,pgan,drsa,tpdf,pcse,rao2026vbot}}.
Early work explored adversarial video translation~\cite{stagan}
and diffusion-based generation guided by hand
layouts~\cite{exo2ego}.
4Diff~\cite{fourdiff} and EgoWorld~\cite{egoworld} use reconstructed
scene geometry for image-level translation, with EgoWorld also
incorporating 3D hand poses.
Video methods differ in the observations they require.
Exo2Ego-V~\cite{exo2egov} and Exo2EgoSyn~\cite{egosyn} use multiple
synchronized exocentric views; Exo2EgoSyn also incorporates relative
camera poses.
EgoExo-Gen~\cite{egoexogen} predicts subsequent egocentric frames
from an exocentric video, an initial egocentric frame, and text,
using hand--object interaction masks as guidance.
WorldWander~\cite{worldwander} explores in-context translation
between ego and exo views, while Syn2Seq-Forcing~\cite{syn2seq}
models the transition between views as a sequence connected by
interpolation.
For synthesis from a single exocentric video, EgoX~\cite{egox}
combines a rendered egocentric prior with geometry-guided attention.
Grounded-Exo2Ego~\cite{grounded} adds object-level semantic
conditioning and re-localizes the target camera within the
reconstructed scene.
Ego-Forge~\cite{egoforge} removes external text prompts and
geometry-guided attention while retaining a depth-based prior.
LEGO~\cite{lego} replaces depth-based reprojection with a learned
view synthesizer based on LVSM~\cite{lvsm}, and uses its confidence
estimates to guide generation. Like EgoX~\cite{egox} and LEGO~\cite{lego}, our method generates
egocentric video from a single exocentric video. For casually recorded
inputs, including those captured by a moving camera, we combine a
rendered scene prior with reconstructed full-body motion and a lattice
that encodes the estimated head-mounted target camera's motion and
projection geometry.

\paragraph{Human-conditioned egocentric video generation.}
Human motion provides a structured condition for first-person
video generation~\rwadd{\cite{dwm,generatedreality,egogeneralist}}.
PEVA~\cite{peva} and EgoControl~\cite{egocontrol} predict egocentric
video from previous egocentric observations and body motion.
PlayerOne~\cite{playerone} uses visual context and human motion for
egocentric simulation, while E$^3$C~\cite{e3c} combines a 3D scene
memory with controls for the camera wearer and other people.
EgoEgo and EgoAllo use head motion for body recovery~\cite{egoego,egoallo} from
egocentric video.
For direct exo-to-ego conversion, EgoExo-WM~\cite{egoexowm}
introduces EgoX-Body, which uses body and projected hand cues~\cite{hamer} to
generate training videos for an egocentric world model.
Exo2EgoHOI~\cite{egohoi} combines scene geometry, articulated hand
renderings, and hand--object relation fields to preserve
interactions across views.
In robot manipulation, AuroraWorld~\cite{aurora} uses structured
spatial, temporal, and motion priors for exo-to-ego generation.
We derive a head-mounted target trajectory from full-body motion reconstructed from the source video.

\paragraph{Camera control and video view synthesis.}
\rwadd{Methods such as} CameraCtrl~\cite{cameractrl} and MotionCtrl~\cite{motionctrl}
condition video generation on camera motion~\rwadd{\cite{cameractrl2,cami2v,ac3d,vd3d}}.
Related work on camera representations includes PRoPE~\cite{prope},
which encodes relative camera geometry in multi-view transformers.
ViewCrafter~\cite{viewcrafter} and GEN3C~\cite{gen3c} guide
generation with renderings of reconstructed 3D content. Stable Virtual Camera~\cite{stablevirtualcamera} synthesizes novel views from input images.
TrajectoryCrafter~\cite{trajectorycrafter},
ReCamMaster~\cite{recam}, ReCapture~\cite{recapture}, Vista4D~\cite{vista4d}, and RealCam~\cite{realcam} generate videos
along new camera trajectories while aiming to preserve the
activity in the source video.
Uni3C~\cite{uni3c} combines scene point clouds and articulated
human models for camera and human-motion control.
Wonder~\cite{wonder} renders a 3D lattice and a colored environment
sphere along a camera trajectory to encode translation and
viewing direction.
We use the lattice for camera motion
and a separate scene render for observed appearance.

\paragraph{Scene and human reconstruction.}
\rwadd{Methods such as} DUSt3R~\cite{dust3r}, VGGT~\cite{vggt}, and $\pi^3$~\cite{pi3}
estimate scene geometry from images~\rwadd{\cite{monst3r,cut3r,spann3r,vggsfm}}, while MASt3R~\cite{mast3r}
combines 3D prediction with image matching.
MoGe-2~\cite{moge2} estimates geometry from a single image;
ViPE~\cite{vipe} and Depth Anything 3~\cite{da3} recover geometry
and camera information from video or multiple views. Related methods address dynamic SLAM~\cite{droidwild}, consistent video depth~\cite{robustcvd}, and bullet-time view synthesis~\cite{btimer}.
SMPL~\cite{smpl}, SMPL-X~\cite{smplx}, and MHR~\cite{mhr} provide
parametric representations of human shape and pose.
\rwadd{Methods such as} SAM 3D Body~\cite{sam3dbody} \rwadd{estimate} human meshes from images~\rwadd{\cite{hmr,hmr2}},
and \rwadd{video-based methods such as} SAM-Body4D~\cite{sambody4d} \rwadd{recover} human mesh sequences from
videos~\rwadd{\cite{wham,tram,onlinehmr}}. Hand-specific methods recover finer geometry~\cite{hamer,wilor}, and human priors aid joint human--scene reconstruction~\cite{josh,human3r}.
We use Pi3 for scene and camera estimates and SAM-Body4D for human motion. We condition MiniMax-H3 Ref2VA~\cite{minimaxh3} on the resulting priors and source video.

\section{Method}
\label{sec:method}


Given an exocentric video $X=\{x_t\}_{t=1}^{T}$ and a selected
person, our goal is to synthesize an egocentric video
$\hat{Y}=\{\hat{y}_t\}_{t=1}^{T}$ of the same activity from that
person's viewpoint. We consider casually recorded monocular
videos captured from an exocentric viewpoint, where the camera
may move during recording.

\subsection{Overview}
\label{sec:method_overview}

\Cref{fig:method_overview} summarizes our pipeline.
For casually captured videos without camera calibration, we first
estimate the source camera trajectory $\{T_t^{\mathrm{exo}}\}$ and
reconstruct scene point clouds from the exocentric video. We also
reconstruct the selected person's 3D body motion. After
aligning the body with the scene, we use the reconstructed
head position and orientation to estimate the ego-camera
trajectory $\{T_t^{\mathrm{ego}}\}$ (\cref{sec:preprocessing}).

We then construct three conditioning videos in the ego view.
The projected RGB prior $P$ shows RGB-colored scene points from
the exocentric video projected into the ego view. The body render $B$ depicts the
person's body motion from the ego view. The lattice render $L$
depicts a synthetic 3D grid from the ego view with the camera's
validity mask applied, providing cues about camera motion,
projection geometry, and the valid image region.

We fine-tune a pretrained video generation model~\cite{minimaxh3} to synthesize
the ego video $\hat{Y}$ from the exo video $X$ and these
three conditions. We describe how the model incorporates these
conditions in \cref{sec:control_conditioning} and how it is
trained and used for generation in \cref{sec:training_inference}.

\subsection{Pre-processing}
\label{sec:preprocessing}

For in-the-wild videos without camera poses, we estimate the
exo-camera trajectory and derive the ego-camera trajectory from
the selected person's reconstructed head pose.
We then construct the conditioning videos $P$, $B$, and $L$.

\begin{figure}[t]
    \centering
    \includegraphics[width=\columnwidth]{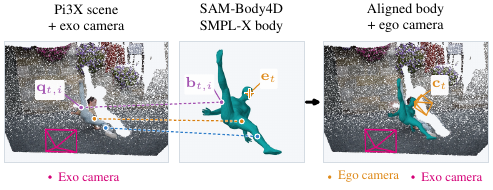}
    \caption{\textbf{Body--scene alignment.}
    Correspondences between scene points $\mathbf{q}_{t,i}$ and body
    points $\mathbf{b}_{t,i}$ are used to align the body with the scene and estimate
    the ego-camera pose.}
    \label{fig:scene_body_alignment}
\end{figure}

\paragraph{Camera estimation for uncalibrated videos.}
We estimate the ego-camera pose by aligning the reconstructed
body with the scene (\cref{fig:scene_body_alignment}).
Given the exo video, Pi3X~\cite{pi3} jointly estimates per-frame
point maps and exo-camera poses, while SAM-Body4D~\cite{sambody4d}
reconstructs the person's body in MHR~\cite{mhr} format, which we convert
to SMPL-X~\cite{smplx}.
To align these reconstructions, we match visible body points
$\mathbf{b}_{t,i}$ to scene points $\mathbf{q}_{t,i}$ at the same
image pixels. Using these correspondences, we fit a shared body
scale $s$ and a per-frame translation $\mathbf{c}_t$ in exo-camera
coordinates by minimizing
\begin{equation}
    \min_{s>0,\,\{\mathbf{c}_t\}}\;\sum_{t,i}
    \left\|\mathbf{q}_{t,i}
    -s(\mathbf{b}_{t,i}-\mathbf{e}_t)-\mathbf{c}_t\right\|_2^2,
    \label{eq:body_scene_alignment}
\end{equation}
where $\mathbf{e}_t$ is the eye position predicted by SAM-Body4D.
The fitted translation $\mathbf{c}_t$ gives the aligned eye position.
We place the ego camera at this position and orient it using
the head pose reconstructed by SAM-Body4D.

\paragraph{Ego-view conditioning.}
For each frame, we project the RGB-colored point cloud from
the exo view into the ego view to obtain $P$.
The body condition $B$ renders 3D human bodies from the ego view.
Following Wonder~\cite{wonder}, we render a synthetic 3D grid and
colored background to obtain $L$, providing parallax and orientation
cues, respectively. The field is fixed in the first ego-camera frame
and rendered using the target trajectory, intrinsics, and lens model,
with invalid projection regions masked. It provides camera cues
even where $P$ lacks scene coverage.

\subsection{Video Encoding and Conditioning}
\label{sec:control_conditioning}

\begin{figure}[t]
    \centering
    \includegraphics[width=\columnwidth]{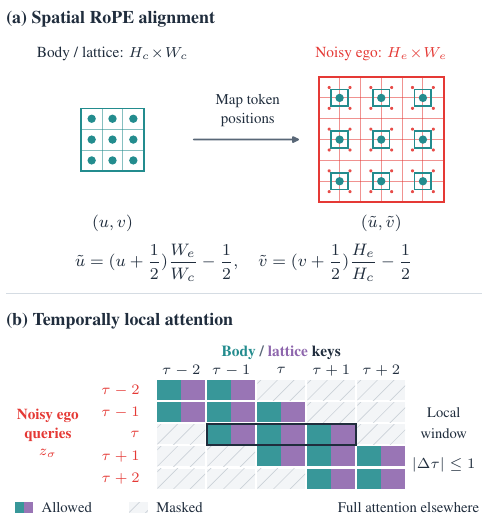}
    \caption{\textbf{Spatial alignment and local attention.}
    (a) RoPE positions for compact body and lattice tokens are mapped
    to noisy ego-grid coordinates.
    (b) Noisy ego queries attend to body/lattice keys only within
    $|\Delta\tau|\leq 1$; the outlined row shows the window for query
    timestep $\tau$. All other token interactions retain full attention.}
    \label{fig:spatiotemporal_alignment}
\end{figure}

Following visual conditioning in video generators~\cite{vace}, a frozen video VAE encodes the source exocentric video $X$,
projected RGB prior $P$, body render $B$, and lattice render $L$
into visual conditioning latents. During training, the VAE
encodes the ego video $Y$, whose latent tokens are noised.
A frozen Qwen3-VL encoder~\cite{qwen3vl} extracts context
features $Q$ from $X$ and the fixed task prompt
``{\fontencoding{OT1}\fontfamily{cmtt}\selectfont
crossview. First-person egocentric view.}''
The transformer jointly processes the noisy ego video tokens,
visual conditioning tokens, and context features $Q$ to
denoise the ego video latents.

\paragraph{Compact control tokens.}
To limit conditioning overhead~\cite{ominicontrol2}, we downsample the rendered body and lattice videos to a
short side of 320 pixels using bilinear interpolation before
encoding them with the video VAE. Compared with encoding
body and lattice videos at the generated ego video's resolution,
this reduces the total input token count by approximately
20--30\% across the datasets.

\paragraph{Spatial alignment.}
Downsampling reduces the conditioning token count but gives
body and lattice tokens a coarser spatial grid than the ego
video tokens. To preserve spatial correspondence, we map
each control token's center into the ego token coordinate
system and use these coordinates for rotary positional
embeddings (RoPE)~\cite{rope,ominicontrol}, as illustrated in
\cref{fig:spatiotemporal_alignment}(a).
Let the ego and control token grids have spatial sizes
$H_e\times W_e$ and $H_c\times W_c$, respectively.
For a control token at spatial index $(u,v)$, we compute
the mapped coordinates as
\begin{equation}
    \tilde{u}=(u+\tfrac12)\frac{W_e}{W_c}-\tfrac12,
    \qquad
    \tilde{v}=(v+\tfrac12)\frac{H_e}{H_c}-\tfrac12.
    \label{eq:control_rope}
\end{equation}
We use these mapped coordinates as the spatial positions
for RoPE on body and lattice tokens, aligning them with
the ego token grid.

\paragraph{Temporally local attention.}
Body motion and camera geometry vary over time, so each
ego timestep should draw its control cues from nearby
timesteps.
Following prior work on temporally aligned motion
conditioning~\cite{meshtoken,wananimate2}, we therefore restrict
attention from ego video tokens to body and lattice tokens
within a local temporal window
(\cref{fig:spatiotemporal_alignment}(b)). An ego token at latent
timestep $\tau$ can attend to these control tokens
only at timesteps $\tau-1$, $\tau$, and $\tau+1$.
The temporal window applies only to attention from ego
video tokens to body and lattice tokens. All other token
interactions retain full self-attention.

\subsection{Training and Inference}
\label{sec:training_inference}

\paragraph{LoRA adapters for different inputs.}
We use the pretrained MiniMax-H3 Ref2VA model~\cite{minimaxh3}
as our backbone. We freeze its weights, the video VAE, and the
Qwen encoder, and train LoRA adapters~\cite{lora} in the
transformer's attention and feed-forward projections.
Each adapted projection has three adapters. Tokens from
the ego video $Y$, exo video $X$, projected RGB prior $P$,
and Qwen features $Q$ share the common adapter.
Tokens from the body render $B$ and lattice render $L$
use the body and lattice adapters, respectively.
For each token $i$ with feature $\mathbf{h}_i$,
we add its group's LoRA update to the frozen projection:
\begin{equation}
    \mathbf{h}'_i =
    W\mathbf{h}_i +
    \frac{\alpha}{d}
    U_{g(i)}V_{g(i)}\mathbf{h}_i,
    \label{eq:token_lora}
\end{equation}
where $g(i)\in\{\mathrm{common},\mathrm{body},\mathrm{lattice}\}$
identifies the token's group. The projection matrix $W$
is frozen and shared across groups, while $U_g$ and $V_g$
are the trainable low-rank matrices for group $g$.
We use adapter rank $d=32$ and scaling parameter $\alpha=32$
for all three token groups.

\paragraph{Training objective.}
Let $z_0$ be the VAE latent of target $Y$.
The conditioning $\mathcal{C}$ contains the visual latents
of $X,P,B,L$ and Qwen features $Q$
(\cref{sec:control_conditioning}).
We sample Gaussian noise $\epsilon$ and a noise level $\sigma$
for linear flow matching~\cite{flowmatching}:
\begin{equation}
    z_\sigma=(1-\sigma)z_0+\sigma\epsilon,
    \qquad v^\star=z_0-\epsilon,
    \label{eq:ego_flow_path}
\end{equation}
where $v^\star$ points toward clean data, following
the backbone's convention.

We then adjust $v^\star$ following Musubi Tuner~\cite{musubituner}
to preserve MiniMax-H3's distilled classifier-free guidance~\cite{minimaxh3,cfg,guideddistillation}
during fine-tuning.
Specifically, we first form
$\mathcal{C}_{\varnothing}$
by replacing only $Q$ with a fixed empty-prompt embedding
and compute
\begin{equation}
    \bar{v}_{\varnothing} =
    \operatorname{sg}\!\left[
    v_\theta(z_\sigma,\sigma;\mathcal{C}_{\varnothing})
    \right],
    \label{eq:null_prediction}
\end{equation}
where $v_\theta$ is the video model with trainable LoRA adapters and
$\operatorname{sg}$ stops gradients. With fixed guidance
scale $\gamma=3.5$, the target and loss are
\begin{align}
    \tilde{v} &= \bar{v}_{\varnothing}
    +\gamma(v^\star-\bar{v}_{\varnothing}), \\
    \mathcal{L} &= \mathbb{E}\!\left[
    \operatorname{MSE}\!\left(
    v_\theta(z_\sigma,\sigma;\mathcal{C}),\tilde{v}
    \right)
    \right].
    \label{eq:ego_training_loss}
\end{align}

\paragraph{Inference.}
Following CrossView Warp~\cite{crossviewwarp}, we combine
our learned LoRA adapters at strength 0.8 with the
pretrained MiniMax-H3 Turbo adapter~\cite{minimaxh3turbo}
at strength 1.0 to improve visual quality.
The Turbo adapter is based on DMD~\cite{dmd} and DMD2~\cite{dmd2}.

\section{Experiments}
\label{sec:experiments}

\subsection{Training Data Preparation}
\label{sec:training_data}

\paragraph{Training datasets.}
We combine datasets with complementary coverage of human
activities, hand--object interactions, and exo camera motion.
Ego-Exo4D~\cite{egoexo4d} provides diverse skilled activities
across real-world environments, such as sports, cooking,
and bike repair. Nymeria~\cite{nymeria} and EgoHTR~\cite{egohtr}
contribute exocentric views captured by cameras mounted on
observers' glasses, introducing natural exocentric viewpoint
changes as observers move.
H2O~\cite{h2o} and ARCTIC~\cite{arctic} enrich the mixture
with fine-grained hand--object manipulation. Finally, we
generate synthetic ego--exo video pairs from TRUMANS~\cite{trumans}
with controllable exocentric camera trajectories, using
panning, following, and orbiting motions to approximate
camera movements in casually recorded videos.
Across all datasets, we construct synchronized training
tuples $(X,Y,P,B,L,Q)$.

In total, we train on 5,728 paired ego--exo clips.
During training, we assign Ego-Exo4D twice the sampling
weight of each other dataset.
\Cref{tab:datasets} reports the clip counts and input
configurations. We use dataset-specific spatial resolutions
and clip lengths to keep the total transformer sequence
length at approximately 20k--22k tokens per training sample.

\paragraph{Depth alignment for calibrated videos.}
Unlike uncalibrated DAVIS videos (\cref{sec:preprocessing}), our
training data provide calibrated exo- and ego-camera poses.
To render $P$ consistently with these poses, we adapt
Grounded-Exo2Ego's alignment strategy~\cite{grounded}, using
calibrated multiview Pi3X depth to estimate one depth scale per clip.
While Grounded-Exo2Ego uses the depth scale to relocate the
ego-camera center, we instead apply its inverse to the scene
point cloud reconstructed from the exocentric video.
We use this same setting for all methods in
\cref{tab:quantitative,tab:ablation}.

\paragraph{Field of view.}
Following Project Aria's calibration validity limits~\cite{projectaria}, we
restrict the egocentric views in Ego-Exo4D and Nymeria
to a FOV of $114.6^{\circ}$ and evaluate only pixels within the validity mask.

\begin{table}[t]
    \centering
    \small
    \setlength{\tabcolsep}{3pt}
    \begin{tabular}{@{}lrccrr@{}}
        \toprule
        Dataset & Clips & \shortstack{Exo\\resolution}
        & \shortstack{Ego\\resolution} & Frames & Tokens \\
        \midrule
        Ego-Exo4D & 3,566 & $896\times512$ & $512\times512$ & 56 & 21.1k \\
        Nymeria   & 612   & $576\times576$ & $576\times576$ & 56 & 21.2k \\
        EgoHTR    & 400   & $416\times416$ & $448\times448$ & 90 & 21.9k \\
        H2O       & 500   & $928\times512$ & $864\times480$ & 39 & 20.3k \\
        ARCTIC    & 500   & $576\times576$ & $864\times608$ & 39 & 20.4k \\
        TRUMANS   & 150   & $512\times288$ & $448\times448$ & 90 & 21.7k \\
        \midrule
        Total & 5,728 & --- & --- & --- & --- \\
        \bottomrule
    \end{tabular}
    \caption{Training data statistics and input configurations.}
    \label{tab:datasets}
\end{table}

\subsection{Experimental Setup}
\label{sec:experimental_setup}

\paragraph{Implementation details.}
We build upon the pretrained MiniMax-H3 Ref2VA
model~\cite{minimaxh3}. We initialize the LoRA parameters
from scratch and optimize them using AdamW~\cite{adamw}
with a learning rate of $10^{-4}$. Training uses BF16 mixed precision with a total
batch size of 8 across eight NVIDIA RTX PRO 6000 GPUs.
At inference, we use 50 Euler sampling steps with a timestep
shift of 12 and no additional classifier-free guidance.

\begin{table*}[t]
    \centering
    \small
    \setlength{\tabcolsep}{3pt}
    \begin{tabular*}{\textwidth}{@{}cl@{\hspace{6pt}}c*{4}{@{\hspace{4pt}}c}@{\hspace{6pt}\extracolsep{\fill}}ccc@{}}
        \toprule
        & Method & PSNR $\uparrow$ & SSIM $\uparrow$
        & LPIPS $\downarrow$ & CLIP-I $\uparrow$ & FVD $\downarrow$
        & Temporal flickering $\uparrow$
        & Motion smoothness $\uparrow$
        & Dynamic degree \\
        \midrule
        \multirow{4}{*}{\rotatebox[origin=c]{90}{\footnotesize\shortstack{\textit{Ego-Exo4D}\\\textit{New Activity}}}}
        & EgoX & 15.44 & 0.5796 & 0.4248 & 0.8655 & 217.29 & \textbf{0.9699} & 0.9876 & 0.8140 \\
        & Vista4D & 13.73 & 0.5021 & 0.4894 & 0.8357 & 461.09 & 0.9685 & 0.9869 & 0.8501 \\
        & CrossView Warp & 13.52 & 0.5102 & 0.4388 & 0.8370 & 578.59 & 0.9654 & \textbf{0.9877} & 0.8320 \\
        & Ours & \textbf{18.85} & \textbf{0.6445} & \textbf{0.2701} & \textbf{0.9089} & \textbf{140.16} & 0.9657 & 0.9866 & 0.8454 \\
        \midrule
        \multirow{4}{*}{\rotatebox[origin=c]{90}{\footnotesize\shortstack{\textit{Ego-Exo4D}\\\textit{New Scene}}}}
        & EgoX & 13.90 & 0.4855 & 0.4758 & 0.8581 & 695.74 & \textbf{0.9708} & 0.9895 & 0.7800 \\
        & Vista4D & 13.26 & 0.4435 & 0.5190 & 0.8207 & 876.15 & 0.9692 & 0.9881 & 0.8100 \\
        & CrossView Warp & 13.74 & 0.4750 & 0.4483 & 0.8476 & 752.66 & 0.9685 & \textbf{0.9900} & 0.8000 \\
        & Ours & \textbf{16.45} & \textbf{0.5504} & \textbf{0.3379} & \textbf{0.8924} & \textbf{506.86} & 0.9665 & 0.9887 & 0.7800 \\
        \midrule
        \multirow{4}{*}{\rotatebox[origin=c]{90}{\footnotesize\shortstack{\textit{Nymeria}\\\textit{New}\\\textit{Participant}}}}
        & EgoX & 12.10 & 0.5294 & 0.5549 & 0.8373 & 640.73 & 0.9553 & 0.9762 & 0.9106 \\
        & Vista4D & 14.59 & 0.5590 & 0.4514 & 0.8552 & 633.25 & \textbf{0.9689} & \textbf{0.9868} & 0.9187 \\
        & CrossView Warp & 15.78 & 0.5818 & 0.4033 & 0.8700 & 571.97 & 0.9628 & 0.9833 & 0.9106 \\
        & Ours & \textbf{19.74} & \textbf{0.6766} & \textbf{0.2786} & \textbf{0.9129} & \textbf{327.32} & 0.9608 & 0.9820 & 0.9756 \\
        \bottomrule
    \end{tabular*}
    \caption{Quantitative comparison on Ego-Exo4D and Nymeria.}
    \label{tab:quantitative}
\end{table*}

\paragraph{Evaluation splits.}
We evaluate quantitatively on Ego-Exo4D and Nymeria.
For Ego-Exo4D, we follow the Seen and Unseen split definitions
of EgoX~\cite{egox}, which we refer to as \emph{New Activity}
(388 clips) and \emph{New Scene} (100 clips), respectively.
For Nymeria, we construct a \emph{New Participant} evaluation
set containing 123 clips.

\paragraph{Baselines.}
We compare with three baselines with publicly available
code: EgoX~\cite{egox}, Vista4D~\cite{vista4d}, and
CrossView Warp~\cite{crossviewwarp}.
EgoX performs geometry-guided exo-to-ego generation;
Vista4D uses 4D point clouds for video reshooting;
CrossView Warp uses depth-warped conditioning with the
same pretrained MiniMax-H3 Ref2VA backbone as ours.

\paragraph{Evaluation metrics.}
Following EgoX~\cite{egox}, we report PSNR~\cite{psnr},
SSIM~\cite{ssim}, LPIPS~\cite{lpips}, and CLIP-I~\cite{clip}
for frame fidelity, FVD~\cite{fvd} for video distribution
similarity, and VBench's~\cite{vbench} temporal
flickering, motion smoothness, and dynamic degree.

\subsection{Quantitative Comparison}
\label{sec:quantitative}

\Cref{tab:quantitative} compares our method with the three
baselines on Ego-Exo4D \emph{New Activity} and \emph{New Scene},
and Nymeria \emph{New Participant}.
Our method achieves the highest PSNR, SSIM, and CLIP-I,
and the lowest LPIPS and FVD on all three splits.
These results show consistent gains in frame-level fidelity
and video distribution similarity across the three evaluation
settings, with temporal flickering and motion smoothness
scores comparable to those of the baselines. Given FVD's sensitivity to appearance~\cite{fvdbias}, we interpret it alongside these temporal metrics.


\begin{figure}[!t]
    \centering
    \includegraphics[width=\columnwidth]{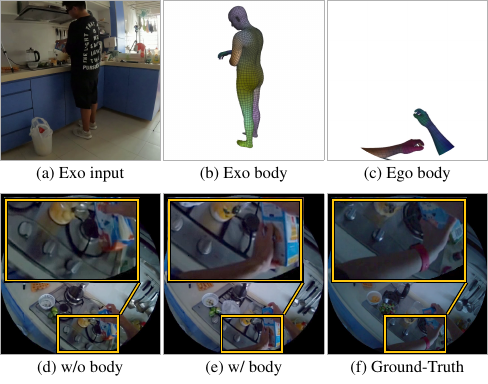}
    \caption{\textbf{Body conditioning comparison.}
    Without body conditioning, the left hand is missing from the generated ego-view
    video (yellow box in (d)); it is visible with body conditioning (e), as in ground truth (f).}
    \label{fig:body_conditioning}
\end{figure}

\begin{figure}[!t]
    \centering
    \includegraphics[width=\columnwidth]{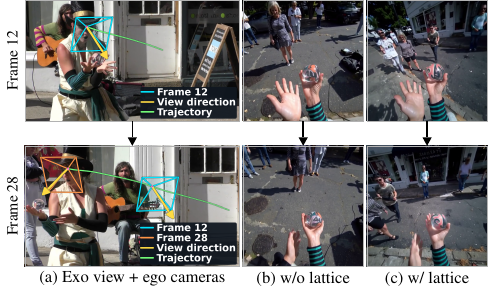}
    \caption{\textbf{Effect of lattice conditioning.}
    From frame 12 to 28, the estimated ego camera moves and turns right (a).
    The generated view does not follow this motion without lattice
    conditioning (b), but follows it more closely with lattice conditioning (c).}
    \label{fig:lattice_conditioning}
\end{figure}

\subsection{Qualitative Comparison}
\label{sec:qualitative}

\Cref{fig:qualitative_paired,fig:qualitative_davis} compare
qualitative results on Nymeria, Ego-Exo4D, and DAVIS
(videos on the supplementary website).
EgoX shows artifacts, and Vista4D and CrossView Warp often retain an exocentric view. Our results depict the actor's viewpoint while preserving the input actions and scene context.

\subsection{Ablation Study}
\label{sec:ablation}

\Cref{tab:ablation} evaluates body conditioning, lattice conditioning,
and mixed-dataset training on Ego-Exo4D \emph{New Scene}.
All three improve PSNR, SSIM, and LPIPS.
\Cref{fig:body_conditioning,fig:lattice_conditioning} show qualitative
ablations of body and lattice conditioning.

\setlength{\textfloatsep}{5pt plus 2pt minus 2pt}

\begin{table}[t]
    \captionsetup{skip=3pt}
    \centering
    \small
    \setlength{\tabcolsep}{2.5pt}
    \begin{tabular}{@{}lrrrrr@{}}
        \toprule
        & PSNR $\uparrow$ & SSIM $\uparrow$
        & LPIPS $\downarrow$ & CLIP-I $\uparrow$ & FVD $\downarrow$ \\
        \midrule
        Full model & \textbf{16.45} & \textbf{0.5504} & \textbf{0.3379} & 0.8924 & 506.86 \\
        w/o body & 16.37 & 0.5482 & 0.3409 & 0.8932 & \textbf{506.37} \\
        w/o lattice & 16.22 & 0.5482 & 0.3386 & \textbf{0.8978} & 522.01 \\
        w/o data mixture & 15.75 & 0.5420 & 0.3471 & 0.8912 & 555.37 \\
        \bottomrule
    \end{tabular}
    \caption{Ablation study on Ego-Exo4D \emph{New Scene}.
    ``w/o data mixture'' uses only the Ego-Exo4D training split
    instead of the six-dataset mixture (\cref{tab:datasets}).}
    \label{tab:ablation}
\end{table}

\section{Conclusion}
\label{sec:conclusion}

We presented Casual Exo2Ego for egocentric video synthesis from a single casual exocentric recording, including moving-camera footage. Experiments show improved fidelity and video distribution similarity, and applicability to in-the-wild videos. Fast motion can cause blur, while sparse projected RGB priors in crowded scenes can hinder generation of the selected person's viewpoint.
Future work could investigate stronger temporal motion modeling for fast actions, and more complete scene priors with stronger person-specific conditioning for crowded scenes.

\begin{figure*}[p]
    \centering
    \input{figures/qualitative/paired_qualitative_figure}
    \ifpdf
        \par\vspace{4pt}
    \else
        \end{figure*}
        \begin{figure*}
        \centering
    \fi
    \input{figures/qualitative/qualitative_figure}
\end{figure*}
\clearpage
\section*{Acknowledgement}
This work is supported by Lenovo, Google, and the UW Reality Lab.

\bibliographystyle{ieeenat_fullname}
\ifpdf
    \bibliography{references}
\else

\fi
\end{document}